\documentclass{article} % For LaTeX2e
\usepackage[margin=1in]{geometry}
\usepackage{times}
\usepackage[authoryear,round]{natbib}

\usepackage{amsmath,amsfonts,bm}

\def\eqref#1{equation~\ref{#1}}
\def\1{\bm{1}}

\DeclareMathAlphabet{\mathsfit}{\encodingdefault}{\sfdefault}{m}{sl}
\SetMathAlphabet{\mathsfit}{bold}{\encodingdefault}{\sfdefault}{bx}{n}

\newcommand{\softplus}{\zeta}
\newcommand{\KL}{D_{\mathrm{KL}}}

\usepackage{hyperref}
\usepackage{url}

\usepackage{multirow}
\usepackage{subcaption}
\usepackage{graphicx}
\usepackage{wrapfig}
\usepackage{amsmath,amssymb,bm}
\usepackage{xcolor}
\usepackage{enumitem}
\newcommand{\calO}{\mathcal{O}}
\newcommand{\calC}{\mathcal{C}}
\newcommand{\JS}{\operatorname{JS}}
\newcommand{\ind}{\mathbb{I}}

\title{Learning to Redirect and Stop: Self-Teaching Control for Reasoning Models}

\author{
    Ke Wang$^{1,*}$ \quad Xiaoyi Wang$^{1}$ \quad
    Linwei Hu$^{1}$ \quad Freddy Lecue$^{1}$ \\[0.7em]
    \small $^{1}$Wells Fargo Bank, N.A., USA
}

\begin{document}

\maketitle

\begin{abstract}
Large language models (LLMs) have demonstrated strong reasoning capabilities through extended chain-of-thought generation, yet they may take suboptimal directions at critical reasoning transitions or continue reasoning after a correct answer has already emerged. We introduce Self-teaching Decision and Exit for Reasoning (SeDER), a lightweight framework that adaptively controls both the direction and length of reasoning while keeping the underlying language model frozen. At its core, a decision-token head selectively intervenes at uncertain reasoning transitions. Using successful rollouts generated by the base model itself, we construct counterfactual alternatives and evaluate them based on their compatibility with successful continuations and stability under short stochastic rollouts. The resulting utility differences yield weighted pairwise preferences for training the decision-token head to rerank plausible reasoning operators, without requiring a stronger teacher, a separate process reward model, or reinforcement learning. We further incorporate a lightweight stopping head that terminates reasoning once a sufficient solution has been reached. Experiments across multiple reasoning benchmarks with DeepSeek-R1-Distill-Qwen-1.5B and 7B demonstrate consistent accuracy improvements while substantially reducing reasoning length. SeDER achieves the highest accuracy among the evaluated baselines across all benchmarks, while ablation studies validate the effectiveness of its utility construction and selective intervention strategy. \footnotemark
\end{abstract}

\begingroup 
\renewcommand{\thefootnote}{\fnsymbol{footnote}} 
\footnotetext[1]{Work performed while at Wells Fargo Bank, N.A.; Ke Wang is no longer affiliated with Wells Fargo.} 
\endgroup

\footnotetext{The views expressed in this paper are solely
those of the authors and do not necessarily reflect the
views of their affiliated institutions.}

\section{Introduction}
\label{introduction}

\begin{figure}[t]
    \centering
    \includegraphics[width=1.0\linewidth]{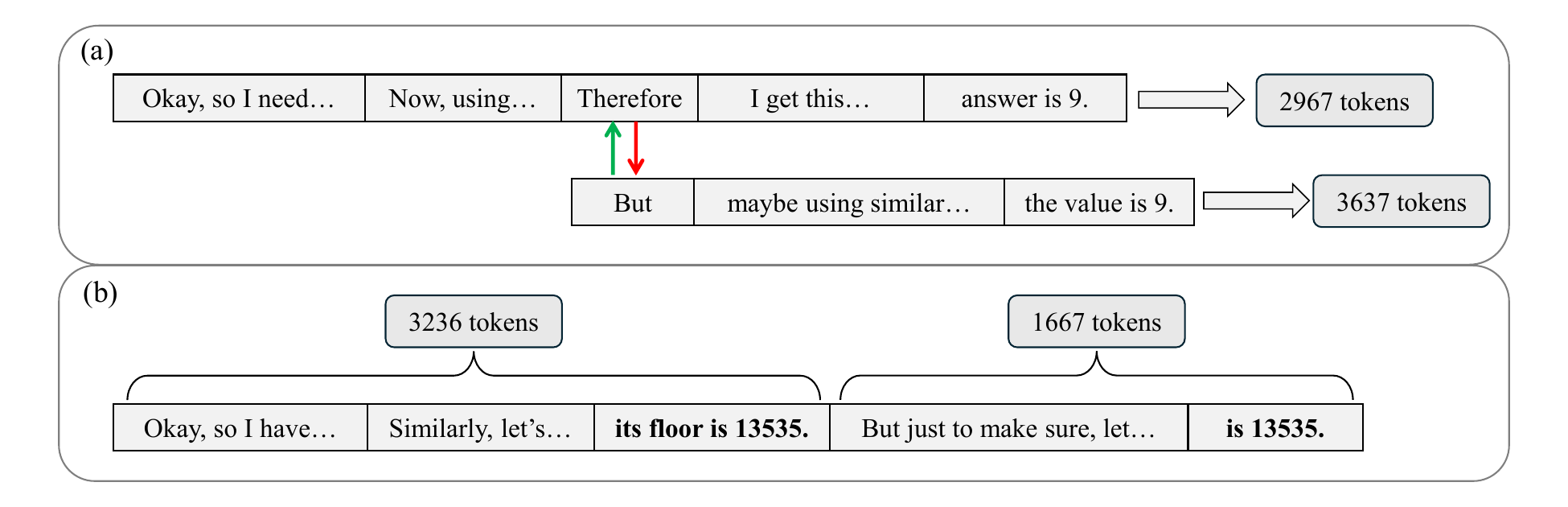}
    \caption{(a) A change in the decision token at a critical reasoning transition leads to unnecessary reasoning. (b) The reasoning model continues reasoning after the correct answer has emerged.}
    \label{fig:intro}
\end{figure}

Large language models (LLMs) \citep{jaech2024openai, guo2025deepseek, chen2026towards, zhang2025system} have achieved increasingly strong performance on complex reasoning tasks by generating extended chains of intermediate reasoning before producing a final answer \citep{wei2022chain, kojima2022large}. However, recent studies show that reasoning models can take suboptimal reasoning directions, leading to incorrect intermediate steps, unnecessary detours, or redundant reasoning \citep{shojaee2026illusion, sui2025stop, jiang2025makes, kang2025first}. Such failures often originate from a relatively small number of consequential transitions, particularly at positions associated with high uncertainty or planning-related tokens \citep{ling2026neural, zhu2026dissecting, shen2026reasoning}. Once an unfavorable transition is taken, subsequent reasoning may remain locally coherent while following a globally incorrect or redundant trajectory. As illustrated in Figure \ref{fig:intro}(a), replacing the token \textit{Therefore} with \textit{But} redirects the subsequent reasoning toward redundant thinking. Conversely, intervening at only a small fraction of such decision points can improve reasoning outcomes. These observations motivate us to identify uncertain transitions at which the model is choosing how to reason next, and to intervene only when that choice is likely to matter.

However, identifying an important decision point is only half of the problem. Once a model is uncertain between several plausible reasoning directions, how should the better direction be determined? Existing approaches often rely on additional supervision or computation, including process reward models \citep{lightman2024let, pmlr-v267-liao25f}, external verifiers or stronger teacher models \citep{ling2026neural}, and multi-branch exploration during inference \citep{wang2022self, sun2024fast}. Reinforcement-learning-based methods can also be effective, but typically require substantially greater training cost and complexity \citep{aggarwal2025l1, arora2026training}. This raises a natural question: can a reasoning model learn to improve its own reasoning decisions without a stronger teacher, a separate guiding model, or reinforcement learning? 

We address this question by exploiting the model's own successful reasoning trajectories. At uncertain reasoning transitions, a successful rollout provides a reference decision whose plausible alternatives can be examined counterfactually using the same base model. We compare these alternatives using local compatibility and stability signals, convert the resulting evidence into pairwise preferences, and train a lightweight decision-token head to guide inference. Importantly, this supervision requires neither a stronger teacher nor a separate reward model: the model learns to improve its reasoning decisions from its own successful behavior.

Reasoning quality is only one dimension of effective deliberation. As illustrated in Figure \ref{fig:intro}(b), reasoning models may also continue generating after the essential answer has already appeared, resulting in redundant verification and, in some cases, harmful self-correction \citep{zhang2025reasoning, nagle2026terminator}. We therefore complement decision-token guidance with an early-stopping module inspired by prior work on learning optimal exit points in chain-of-thought reasoning. We train a lightweight stopping head to detect when further reasoning is no longer necessary and apply it during inference. Together, the two modules address complementary aspects of reasoning control: the decision-token head determines which direction to take at uncertain transitions, while the stopping head determines when further reasoning should terminate. We refer to the resulting framework as SeDER (Self-teaching Decision and Exit for Reasoning). Our main contributions are as follows:

\textbf{Self-teaching decision-token guidance.}
We introduce a lightweight mechanism that selectively reranks reasoning operators at low-confidence transitions while keeping the base language model frozen. Unlike approaches based on stronger-teacher distillation, cross-model delegation, or external process reward models, the decision head requires no stronger or separate guiding model.

\textbf{Self-derived counterfactual preference learning.}
We construct supervision from the base model's own successful rollouts by comparing the local consequences of alternative reasoning operators. Compatibility with a successful continuation and stability under short stochastic rollouts are combined into a local utility, which is converted into weighted pairwise preferences for training the decision head.

\textbf{Selective control of reasoning direction and length.}
We combine decision-token intervention with a lightweight stopping module that detects when sufficient reasoning has already been completed, providing complementary control over both the direction and duration of reasoning without modifying the underlying language model.

\section{Related Work}
\label{related_works}

\textbf{Inference-Time Dynamic Reasoning and Test-Time Scaling.} Test-time scaling improves LLM reasoning by allocating additional computation during inference without updating the underlying model. A straightforward paradigm is parallel sampling, including self-consistency and Best-of-N, which generates multiple reasoning trajectories and aggregates or selects promising solutions \citep{wang2022self, snell2024scaling}. More structured approaches explicitly explore alternative reasoning paths, such as Tree of Thoughts (ToT) \citep{yao2023tree} and Monte Carlo Tree Search (MCTS)-based methods \citep{hao2023reasoning, zhou2023language, qi2025mutual}. Another line of work employs process reward models (PRMs) to guide inference \citep{sun2024fast, pmlr-v267-liao25f, pmlr-v267-liu25aq}. More recently, confidence- and uncertainty-aware methods dynamically allocate test-time computation according to model confidence, entropy, or reasoning progress, selectively expanding, pruning, or terminating reasoning paths \citep{ding2025dynamic, li2025fastmcts, fu2024efficiently, xu2025dts, scalena2025eager, zhang2025entropy}. Moreover, NCoTS \citep{ling2026neural} formulates reasoning as a search over discrete reasoning operators and uses learned potential and progress estimators to select promising reasoning directions, whereas GUARD \citep{zhu2026dissecting} detects high-risk transitions through entropy and performs targeted short-horizon branching.

\textbf{Training-Based Efficient Reasoning.} A growing body of work improves reasoning efficiency through post-training, primarily using reinforcement learning (RL) or supervised fine-tuning (SFT). RL-based approaches design correctness-conditioned or adaptive length rewards to improve the trade-off between reasoning accuracy and generation length \citep{xu2025toward, team2025kimi, yeo2025demystifying, aggarwal2025l1, arora2026training, zhang2025continue, dumitru2025conciserl, zhang2025adaptthink, hou2026thinkprune, liu2026learn, lou2025adacot, jiang2026think, dai2026s, fang2026thinkless, gao2026far, tu2026learning, cheng2026optimizing, nie2026attnpo}. SFT-based approaches construct concise reasoning demonstrations and fine-tune models to internalize more efficient reasoning behaviors. Representative strategies include compressing existing long reasoning traces \citep{kang2025c3ot, xia2025tokenskip}, training models to skip unnecessary reasoning steps \citep{liu2024can}, learning from explicitly controlled token budgets \citep{han2025token}, and selecting short correct trajectories from sampled solutions as supervision \citep{munkhbat2025self}. Collectively, these approaches improve reasoning efficiency by modifying the model's post-training objective or training distribution.

\textbf{Adaptive Early Stopping for Reasoning.} Another line of work improves inference efficiency by terminating reasoning once further computation is deemed unnecessary. Training-free methods monitor signals such as model confidence or answer consistency during generation and trigger early exit when a predefined criterion is satisfied \citep{fu2024efficiently, Wang2025EntropyA, mao2025early, yang2026dynamic}. Alternatively, learning-based approaches train lightweight probes or classifiers to predict when reasoning can be safely terminated \citep{zhang2025reasoning, liu2025answer, wu2025thought, jiang2025flashthink, yang2025specexit, nagle2026terminator}.

\section{Method}
\label{sec:method}

\subsection{Overview and Key Reasoning Points}
\label{sec:overview}
We view a reasoning trace as a sequence of tokens whose trajectory is shaped by a small number of consequential transition points. Our method targets two complementary failure modes at such points: \emph{which reasoning direction to take next} and \emph{when to stop reasoning}. We therefore augment a frozen base language model with two lightweight modules: (i) a \emph{decision-token head} that reranks plausible reasoning operators at uncertain transitions, and (ii) a \emph{stopping head} that predicts when a correct answer has already emerged and further reasoning is unnecessary. Both heads are trained from rollouts generated by the base model itself; no stronger teacher model is required. We refer to this framework as SeDER (Self-teaching Decision and Exit for Reasoning).

Let a problem be $q$ and a generated reasoning trace be $\bm{x}=(x_1,\ldots,x_N)$. We define a set of reasoning operators $\calO$ (e.g., \texttt{Therefore}, \texttt{But}, \texttt{Wait}); surface-form variants that differ only in capitalization or leading whitespace are mapped to the same canonical operator (the full operator set and mapping are given in Appendix~\ref{app:operators}). Following \citet{ling2026neural}, we treat these reasoning operators as important control points that help guide the reasoning. At position $t$, an operator token is treated as an \emph{uncertain decision point} when its generation probability is below a threshold,
\begin{equation}
    p_\theta(x_t\mid q,x_{<t}) < \tau_{\mathrm{conf}},
    \label{eq:uncertain}
\end{equation}
optionally together with a small margin between the two most likely canonical operators. Relatedly, \citet{pmlr-v267-liu25aq} partitions reasoning traces at low-confidence tokens and demonstrates the effectiveness of this approach. We focus the decision-token head on these low-confidence operator transitions, where a local change in reasoning direction is most likely to matter.

\subsection{Decision-Token Head}
\label{sec:pot}

\paragraph{Reference rollouts and candidate operators.}
For each problem, we sample multiple reasoning rollouts from the base model, retain the correct rollouts, and choose the shortest correct rollout as the reference trajectory $\bm{x}^{\star}$. For every uncertain decision point $t$ in this trajectory, the sampled operator is denoted $o_t^{+}\in\calO$. We aggregate the base-model probability mass of surface-form tokens into canonical operators and select up to $K$ highest-probability alternative operators whose probability exceeds $\tau_{\mathrm{alt}}$. This yields a candidate set $\calC_t$ containing $o_t^{+}$ and plausible counterfactual alternatives.

\paragraph{Counterfactual local utility.}
For each candidate operator $o\in\calC_t$, we replace the reference operator at position $t$ with $o$ and evaluate the resulting local continuation using two signals: \emph{alignment} with the successful reference continuation and \emph{stability} of short stochastic continuations.

Let $\tilde{x}_{\le t}^{(o)}=(x_1^{\star},\ldots,x_{t-1}^{\star},o)$ be the counterfactual prefix, and let $\bm{b}_t=(x_{t+1}^{\star},\ldots,x_{t+L}^{\star})$ denote the next $L$ tokens of the successful reference trajectory. The alignment score is the average teacher-forced log-likelihood of this continuation under the same base model:
\begin{equation}
A_t(o)=\frac{1}{|\bm{b}_t|}\sum_{\ell=1}^{|\bm{b}_t|}
\log p_\theta\!\left(b_{t,\ell}\mid q,\tilde{x}_{\le t}^{(o)},b_{t,<\ell}\right).
\label{eq:alignment}
\end{equation}
A larger $A_t(o)$ means that replacing the original operator by $o$ remains compatible with the continuation of a successful reasoning trace.

To measure stability, we sample $B$ short branches of $L$ tokens after the counterfactual prefix $\tilde{x}_{\le t}^{(o)}$. Let $p_{o,r}^{(\ell)}$ be the next-token distribution at step $\ell\in\{1,\ldots,L\}$ in branch $r$. For branches $r$ and $s$,
\begin{align}
\JS\!\left(p_{o,r}^{(\ell)},p_{o,s}^{(\ell)}\right)
=\frac{1}{2}\KL\!\left(p_{o,r}^{(\ell)}\middle\|m\right)
 +\frac{1}{2}\KL\!\left(p_{o,s}^{(\ell)}\middle\|m\right), 
m =\frac{1}{2}\left(p_{o,r}^{(\ell)}+p_{o,s}^{(\ell)}\right).
\end{align}
We average this divergence over valid local steps and all branch pairs and negate it:
\begin{equation}
S_t(o)=-\frac{1}{|\mathcal{P}_t(o)|}
\sum_{(r,s,\ell)\in\mathcal{P}_t(o)}
\JS\!\left(p_{o,r}^{(\ell)},p_{o,s}^{(\ell)}\right),
\label{eq:stability}
\end{equation}
so that a larger $S_t(o)$ indicates more stable local behavior. The candidate utility is
\begin{equation}
U_t(o)=\alpha S_t(o)+\beta A_t(o),
\label{eq:utility}
\end{equation}
where $\alpha$ and $\beta$ are configurable coefficients.

\begin{wrapfigure}{r}{0.52\textwidth}
    \centering
    \includegraphics[width=0.95\linewidth]{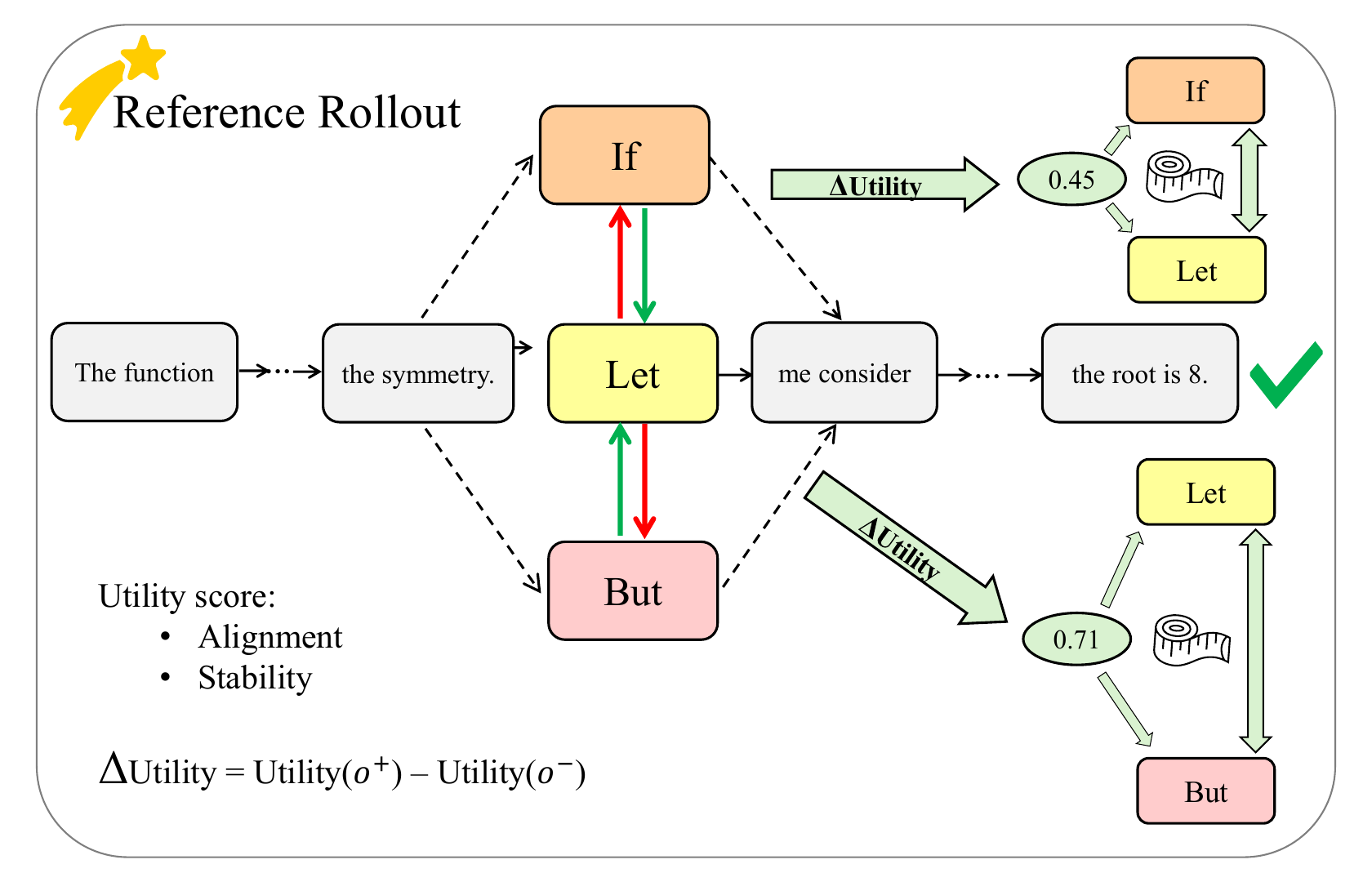}
    \caption{Construction of decision-token pairs.}
    \label{fig:data_build}
\end{wrapfigure}

\paragraph{Preference construction.}
For each alternative $o^-\in\calC_t\setminus\{o_t^+\}$, we compute
\begin{equation}
\Delta U_t(o^-)=U_t(o_t^+)-U_t(o^-).
\label{eq:utility_diff}
\end{equation}
We use this utility gap as the preference weight,
$w_t(o^-) = \Delta U_t(o^-)$,
which measures the strength of preference for the reference operator over the alternative.
We emit the pair $(x_{<t}^{\star}, o_t^+, o^-, w_t)$ only when
$w_t > m_{\mathrm{pair}}$.
Thus, training focuses on counterfactual comparisons for which the reference operator has sufficiently stronger local evidence. Figure \ref{fig:data_build} illustrates the preference construction step and the role of the utility gap.

\paragraph{Decision-token head training.}
The base language model is frozen. To control cost and emphasize the recent reasoning state, we retain at most the most recent $M$ tokens of the pre-decision prefix,
\begin{equation}
\bar{\bm{x}}_{<t}=\operatorname{suffix}_{M}(\bm{x}^{\star}_{<t}).
\label{eq:dec_train_prefix}
\end{equation}
Let $h_t\in\mathbb{R}^{d}$ denote the final non-padding hidden state obtained from the frozen model on $(q,\bar{\bm{x}}_{<t})$; this is the causal state immediately before the operator at position $t$ is generated. The decision-token head is a bias-free linear map $W\in\mathbb{R}^{|\calO|\times d}$,
\begin{equation}
s_\phi(o\mid q,\bar{\bm{x}}_{<t})=W_o^\top h_t.
\label{eq:pot-score}
\end{equation}
Rows of $W$ are initialized by averaging the corresponding output-head vectors of all surface-form token IDs mapped to each canonical operator (Appendix~\ref{app:operators}). Only $W$ is optimized.

For a preference pair $(o^+,o^-,w)$, we use a weighted pairwise logistic loss,
\begin{equation}
\mathcal{L}_{\mathrm{decision}}
=\frac{1}{B_{\mathrm{tr}}}\sum_{i=1}^{B_{\mathrm{tr}}}
 w_i\,\softplus\!\left(m_{\mathrm{tr}}-s_\phi(o_i^+)+s_\phi(o_i^-)\right),
\label{eq:pot-loss}
\end{equation}
where $\softplus\!\left(z\right)=\log(1+\exp(z))$ is the softplus function and $m_{\mathrm{tr}}$ is an optional training margin. For $m_{\mathrm{tr}}=0$, Eq.~\ref{eq:pot-loss} is equivalent to maximizing $\sigma(s_\phi(o^+)-s_\phi(o^-))$. The weight $w$ is given by the utility gap in Eq.~\ref{eq:utility_diff}, so pairs with larger utility differences receive greater emphasis during training. Hence the head learns a context-dependent preference over reasoning operators.

\subsection{Stopping Head}
\label{sec:stop}
The stopping head addresses a complementary question: whether the model has already reached a correct answer and should terminate its internal reasoning. Inspired by \citet{nagle2026terminator}, we train a classifier to detect when reasoning can terminate early. Specifically, we generate multiple rollouts and retain only those whose final answers are correct. For each successful rollout, we locate the earliest token index $t^{\star}$ at which the generated prefix already contains an answer matching the gold answer under the task-specific answer-matching procedure. We then assign token-level labels
\begin{equation}
y_t=\ind[t\ge t^{\star}],
\label{eq:stop-label}
\end{equation}
within the reasoning span; tokens outside that span are masked from the loss.

The frozen base model produces token representations $H=(h_1,\ldots,h_T)$. The stopping module consists of a decoder block $g_\psi$, initialized by copying the final decoder block of the base model, followed by a binary linear classifier $(w_s,b_s)$:
\begin{equation}
\tilde{h}_t=g_\psi(H)_t,\qquad
z_t=w_s^\top\tilde{h}_t+b_s,\qquad
p_{\mathrm{stop},t}=\sigma(z_t).
\label{eq:stop-head}
\end{equation}
The copied block and classifier are trainable while the base model remains frozen. With a binary mask $m_t$ indicating valid reasoning tokens, the loss is masked binary cross-entropy,
\begin{equation}
\mathcal{L}_{\mathrm{stop}}
=\frac{\sum_t m_t\,\mathrm{BCEWithLogits}(z_t,y_t)}{\sum_t m_t}.
\label{eq:stop-loss}
\end{equation}
Long traces are split into bounded-length windows for training; details are given in Appendix~\ref{app:stop-details}.

\begin{figure}[t]
    \centering
    \includegraphics[width=1.0\linewidth]{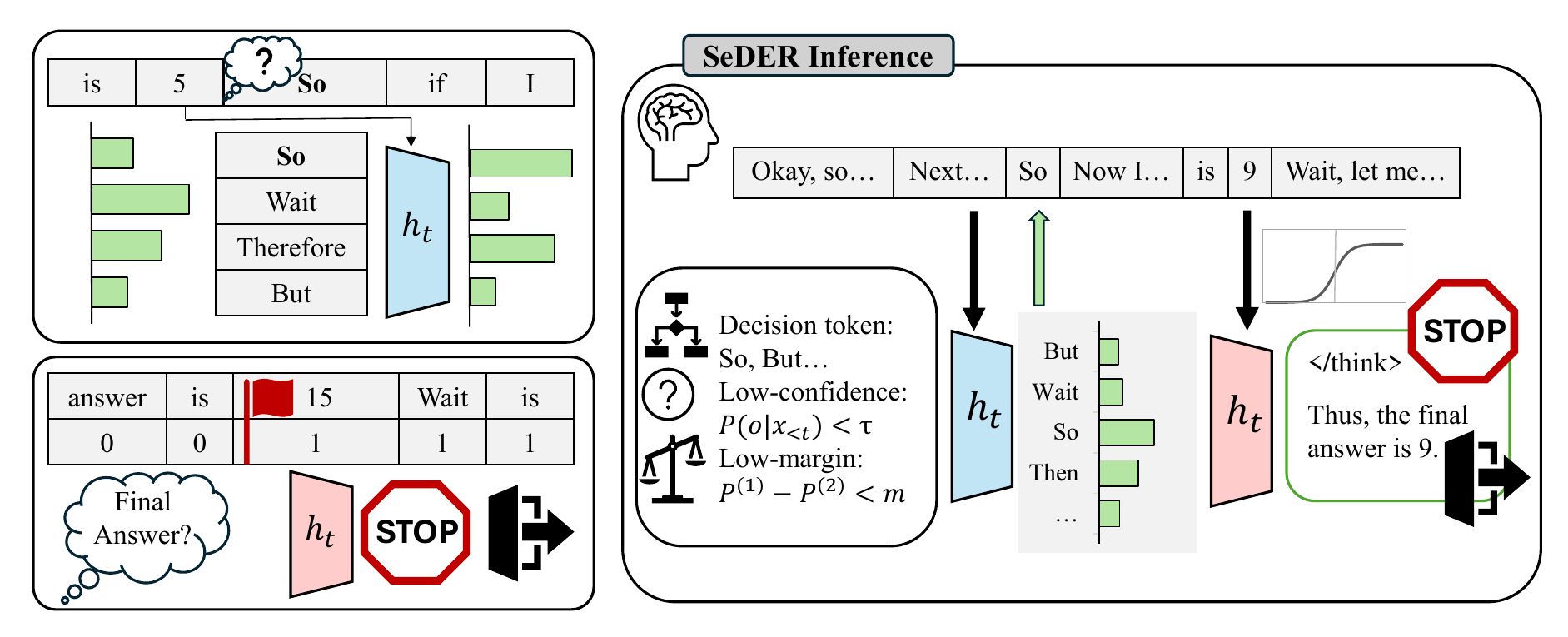}
    \caption{Overview of SeDER. The decision-token head learns operator preferences, while the stopping head detects when the correct answer first emerges. During inference, they guide uncertain reasoning transitions and enable early exit from reasoning.}
    \label{fig:inference}
\end{figure}

\subsection{Inference}
\label{sec:inference}
During autoregressive generation, the base model first proposes a provisional next token $\tilde{x}_t$ from the current sampling distribution conditioned on $(q,x_{<t})$. We invoke the decision-token head only when this proposal is an uncertain reasoning transition. Specifically, let $\tilde{o}_t$ denote the canonical operator associated with $\tilde{x}_t$, and let $\hat p_t(\tilde{x}_t)$ be its proposal probability. The token is eligible for intervention if $\tilde{o}_t\in\calO$ and
\begin{equation}
\hat p_t(\tilde{x}_t)<\tau_{\mathrm{conf}},\qquad
\Delta_t^{\mathrm{op}}=P_{\mathrm{LM},t}^{(1)}-P_{\mathrm{LM},t}^{(2)}\le \tau_{\mathrm{margin}},
\label{eq:infer-decision}
\end{equation}
where $P_{\mathrm{LM},t}^{(1)}$ and $P_{\mathrm{LM},t}^{(2)}$ are the two largest canonical-operator probability masses under the base model. Importantly, the provisional token is not appended before reranking. We retain at most the most recent $M$ tokens of the pre-decision prefix,
\begin{equation}
\bar{\bm{x}}_{<t}
=
\operatorname{suffix}_M(\bm{x}_{<t}).
\label{eq:x_prefix_inference}
\end{equation}
so that the decision-token head uses the same pre-decision context length used during training.

Let $P_{\mathrm{LM}}(o\mid q,x_{<t})$ be the base-model probability of canonical operator $o$, obtained by summing the full-vocabulary probability mass over its surface-form token IDs. We retain the top-$K$ canonical operators as the candidate set and compute the decision-token-only reranking score
\begin{equation}
R_t(o)=\log P_{\mathrm{LM}}(o\mid q,x_{<t})
+\lambda_{\mathrm{decision}}\,s_\phi(o\mid q,\bar{\bm{x}}_{<t}),
\label{eq:rerank}
\end{equation}
where $s_\phi(o\mid q,\bar{\bm{x}}_{<t})$ is defined in Eq.~\ref{eq:pot-score}, $\lambda_{\mathrm{decision}}$ controls the contribution of the learned decision-token score, and we set $\lambda_{\mathrm{decision}} = 1$ in all experiments.
The final operator is greedily selected or sampled from these reranked scores and only then appended to the sequence. Thus the learned decision-token preference modifies the base model's operator distribution only at uncertain decision points, while the original generation is left unchanged elsewhere.

The stopping head operates only while the model is inside its reasoning span. After each generated token, we evaluate the probability $p_{\mathrm{stop},t}$ defined in Eq.~\ref{eq:stop-head} on a bounded recent context and form a binary vote $v_t=\ind[p_{\mathrm{stop},t}\ge\tau_s]$. To avoid premature termination from an isolated high score, we trigger stopping only when a sufficient number of recent votes are positive. When the criterion fires, we explicitly append the tokenization of the end-of-reasoning delimiter \texttt{</think>} to the generated sequence. This closes the reasoning span, disables further stop-head intervention for that span, and returns generation to the frozen base model, which continues autoregressively to produce the final answer. Hence the stopping head performs an \emph{early exit from reasoning}, rather than terminating response generation altogether. Figure \ref{fig:inference} provides an overview of SeDER, illustrating how the decision-token and stopping heads are trained and applied to control reasoning during inference.

\section{Experiments}

\subsection{Experimental Setup}

\paragraph{Training.}
We train the decision-token and stopping heads for DeepSeek-R1-Distill-Qwen-1.5B and DeepSeek-R1-Distill-Qwen-7B \citep{guo2025deepseek, yang2025qwen3}. We randomly sample 5,000 questions from the DeepScaleR-Preview dataset \citep{deepscaler2025} and generate four rollouts per question to construct the decision-token preference pairs and stopping labels described in Section~\ref{sec:method}. For data construction, we set the local branch length in the utility function of Eq.~\ref{eq:utility} to $L=32$, with both the alignment and stability coefficients set to 1. We use a confidence threshold of 0.2 and a margin threshold of 0.3 for identifying uncertain decision points as defined in Eq.~\ref{eq:uncertain}. We train both heads on the resulting data and use a prefix window of $M=512$ tokens for the decision-token head, following Eq.~\ref{eq:dec_train_prefix}. Data generation and training are performed on four NVIDIA H200 GPUs. Additional training details are provided in Appendix~\ref{app:training}.

\paragraph{Evaluation.}
We evaluate our method on four mathematical reasoning benchmarks with varying levels of difficulty: MATH-500 \citep{hendrycksmath2021}, GSM8K \citep{cobbe2021training}, AMC23, and AIME24. We generate four rollouts per problem for MATH-500 and GSM8K and eight rollouts for AMC23 and AIME24. We use a sampling temperature of 0.6 and top-$p$ of 0.95. The maximum generation length is 16,384 tokens for MATH-500 and GSM8K and 32,768 tokens for AMC23 and AIME24. We use a prefix window of $M=512$ tokens as defined in Eq.~\ref{eq:x_prefix_inference}, together with a confidence threshold of 0.2 and a margin threshold of 0.3 in Eq.~\ref{eq:infer-decision}. Under these settings, uncertain decision tokens account for approximately 2\% of all generated tokens. This is consistent with the 2\% rate adopted by AdaptiveStep \citep{pmlr-v267-liu25aq}, which motivates this choice by relating it to the proportion of deliberate, effortful thinking in human cognition reported by \citet{kahneman2011thinking}. We set the stopping threshold to 0.7, using a relatively conservative value to reduce the risk of premature termination and prioritize reasoning accuracy. We report Pass@1 accuracy (Acc.) and average reasoning-trace length. Additional evaluation details are provided in Appendix~\ref{app:evaluation}.

\paragraph{Baselines.}
We compare our method against six baselines: the original DeepSeek-R1-Distill models, supervised fine-tuning (SFT), AdaptThink \citep{zhang2025adaptthink}, LASER \citep{liu2026learn}, LC-R1 \citep{cheng2026optimizing}, and NCoTS \citep{ling2026neural}. For SFT, we use the same rollouts employed to construct our decision-token training data, selecting the shortest correct rollout as the training target. Additional SFT training details are provided in Appendix~\ref{app:sft}.

\subsection{Main Results}

Table~\ref{tab:main-results} compares the accuracy and reasoning-trace length of our method with the baselines for both DeepSeek-R1-Distill-Qwen-1.5B and 7B. Our method SeDER consistently achieves the highest accuracy across all benchmarks for both model sizes. The improvement over the original model is generally larger for the 1.5B model than for the 7B model, likely because the stronger 7B model leaves less room for improvement. We also observe larger gains on more challenging benchmarks such as AIME24 and AMC23 than on the relatively easier GSM8K.

Our method also produces shorter reasoning traces than the original model across all benchmarks and both model sizes. The degree of reduction varies across datasets: it is particularly substantial on MATH-500 and GSM8K, reaching approximately 50\% on GSM8K with the 7B model, while the reduction is smaller on AIME24. Our traces remain longer than those of several efficiency-oriented baselines. This is partly because we use a fixed, conservative stopping threshold of 0.7 across all models and benchmarks to avoid aggressive early exits that may hurt accuracy. Moreover, unlike RL-based approaches such as AdaptThink, LASER and LC-R1, which directly modify the model's reasoning behavior through post-training, our method keeps the base model frozen and relies only on lightweight auxiliary heads, substantially reducing training overhead. The additional inference overhead introduced by SeDER is small: the auxiliary heads contain only a tiny fraction of the parameters of the base model, decision-token interventions occur sparsely, and the stopping head can further offset this cost by terminating reasoning early.

\begin{table}[t]
\caption{Comparison of reasoning performance and generation length across benchmarks. SeDER consistently achieves the highest accuracy across all benchmarks for both models. }
\label{tab:main-results}
\begin{center}
\small
\begin{tabular}{l|cc|cc|cc|cc}
\hline
\multirow{2}{*}{Method}
& \multicolumn{2}{c|}{MATH-500}
& \multicolumn{2}{c|}{AMC23}
& \multicolumn{2}{c|}{AIME24}
& \multicolumn{2}{c}{GSM8K} \\
& Acc & Length
& Acc & Length
& Acc & Length
& Acc & Length \\
\hline

\multicolumn{9}{l}{\rule{0pt}{2.4ex}\textit{DeepSeek-R1-Distill-Qwen-1.5B}}\\

\hline
Original
& 83.9 & 5042
& 71.6 & 8202
& 28.9 & 15956
& 83.4 & 2294 \\

SFT
& 80.5 & 4645
& 65.6 & 8386
& 30.8 & 20466
& 83.1 & 2048 \\

AdaptThink
& 82.0 & 1782
& 67.0  & 3510
& 31.0 & 6679
& 83.1 & 480 \\

LASER
& 85.6 & 2736
& 75.9 & 4162
& 31.5 & 6589
& 82.3 & 1064\\

LC-R1
& 82.5 & 2233
& 61.7 & 3947
&  23.6  & 7122
& 82.7 & 841 \\

NCoTS
&  81.5  & 3180
& 67.5 & 3768
& 33.3  & 6897
& 85.4 & 954 \\

Ours (SeDER)
& \textbf{87.1} & 3166
& \textbf{77.2} & 4504
& \textbf{36.9} & 9192
& \textbf{87.4} & 1377 \\

\hline
\multicolumn{9}{l}{\rule{0pt}{2.4ex}\textit{DeepSeek-R1-Distill-Qwen-7B}} \\

\hline
Original
& 92.6 & 4017
& 88.4 & 6433
& 53.1 & 13414
& 91.6 & 1842 \\

SFT
& 91.6 & 3442
& 89.1 & 6953
& 57.5 & 13623
& 92.3 & 1484 \\

AdaptThink
& 92.0 & 1875
&  87.5  & 3287
& 55.6 & 8599
& 90.9 & 309 \\

LASER
& 92.2 & 2317
& 89.7 & 3733
& 54.4 & 6320
&  93.0 & 968 \\

LC-R1
& 90.4 & 1568
& 79.1 & 3453
&  52.7  & 6087
& 88.1 & 450 \\

NCoTS
&  91.9  & 3012
& 81.5 & 3459
& 51.0  & 7238
& 92.6 & 899 \\

Ours (SeDER)
& \textbf{93.7} & 2617
& \textbf{92.2} & 4508
& \textbf{59.7} & 11396
& \textbf{93.8} & 947 \\

\hline
\end{tabular}
\end{center}
\end{table}

\subsection{Ablation Study}
\label{sec:ablation}

We conduct ablation studies covering both data construction and inference strategies. Since the decision-token head is the primary component of our method, we focus mainly on its design choices. We report results for the 1.5B model on MATH-500 and AMC23 in the main text, with 7B results provided in Appendix~\ref{app:ablation}.

\paragraph{Utility score.}
As described in Section~\ref{sec:pot}, the utility score used to construct preference pairs consists of alignment and stability components. We evaluate the contribution of each component by setting its coefficient to zero in Eq.~\ref{eq:utility} while keeping all other training and inference settings unchanged. Table~\ref{tab:ablation-utility} reports the resulting accuracy and reasoning length. Removing either component reduces accuracy, with a larger degradation when the alignment score is removed. This suggests that alignment with the successful reference continuation provides the primary preference signal, while stability serves as a complementary measure of the reliability of alternative reasoning directions.

\begin{table}[t]
\caption{Ablation study of the utility score. Original denotes the base model, while Ours (SeDER) denotes the full setting used in the main results experiments.}
\label{tab:ablation-utility}
\begin{center}
\small
\begin{tabular}{ll|cccc}
\hline
Dataset & Metric
& Original
& Ours (SeDER)
& No stability
& No alignment \\
\hline

\multirow{2}{*}{MATH-500}
& Acc
& 83.9
& \textbf{87.1}
& 86.9
& 85.6 \\
& Length
& 5042
& 3166
& 3116
& 3155 \\
\hline

\multirow{2}{*}{AMC23}
& Acc
& 71.6
& \textbf{77.2}
& 75.0
& 72.5 \\
& Length
& 8202
& 4504
& 5047
& 4664 \\
\hline

\end{tabular}
\end{center}
\end{table}

\paragraph{Prefix window size.}
We use a 512-token look-back prefix window for the decision-token head during both training and inference, as defined in Eqs.~\ref{eq:dec_train_prefix} and \ref{eq:x_prefix_inference}. To examine the effect of this choice, we compare window sizes of 128, 512, and 1,024 tokens. As shown in Table~\ref{tab:window-ablation}, a window size of 512 achieves the best overall performance. Both shorter and longer contexts lead to modest accuracy decreases, with the degradation being more pronounced at 128 tokens. This suggests that a moderate context window provides sufficient information about the recent reasoning state without requiring a substantially longer history.

\begin{table}[t]
\caption{Ablation study of the decision-token head prefix window size. Original denotes the base model, and SeDER-512 denotes SeDER with a 512-token prefix window.}
\label{tab:window-ablation}
\begin{center}
\small
\begin{tabular}{ll|cccc}
\hline
Dataset & Metric
& Original
& SeDER-128
& SeDER-512
& SeDER-1024 \\
\hline

\multirow{2}{*}{MATH-500}
& Acc
& 83.9
& 86.2
& \textbf{87.1}
& 86.8 \\
& Length
& 5042
& 3235
& 3166
& 3193 \\
\hline

\multirow{2}{*}{AMC23}
& Acc
& 71.6
& 75.9
& \textbf{77.2}
& 76.6 \\
& Length
& 8202
& 5111
& 4504
& 4567 \\
\hline

\end{tabular}
\end{center}
\end{table}

\paragraph{Inference strategy.}
We further examine how the choice of intervention positions affects performance. In our default strategy, the decision-token head intervenes only at low-confidence, high-uncertainty operator positions, while the stopping head determines when to terminate reasoning. We compare against three variants. \emph{Intervene-All} applies the decision-token head to nearly all reasoning-operator positions by relaxing both the confidence and margin thresholds to 0.9.  \emph{Intervene-Step} instead applies the head at decision tokens following reasoning-step boundaries marked by the delimiter ``\texttt{\textbackslash n\textbackslash n}'', following prior work \citep{yang2025speculative, ling2026neural}. Finally, \emph{No-Stop} disables the stopping head while retaining our default decision-token intervention strategy.

\begin{figure*}[t]
    \centering

    \begin{subfigure}[t]{0.48\textwidth}
        \centering
        \includegraphics[width=\linewidth]{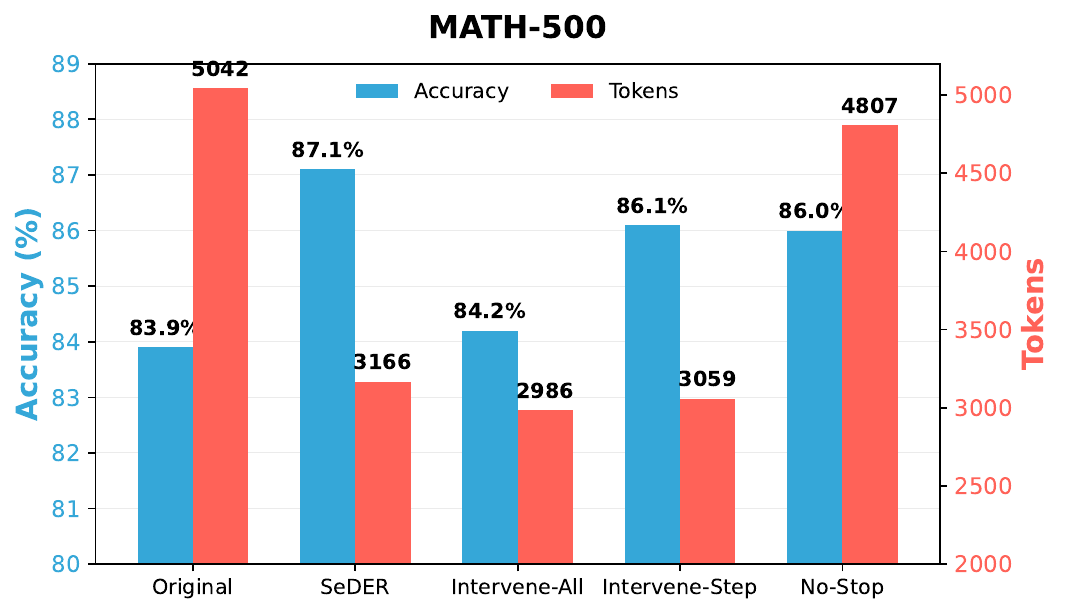}
        \caption{MATH-500}
        \label{fig:inference_math500}
    \end{subfigure}
    \hfill
    \begin{subfigure}[t]{0.48\textwidth}
        \centering
        \includegraphics[width=\linewidth]{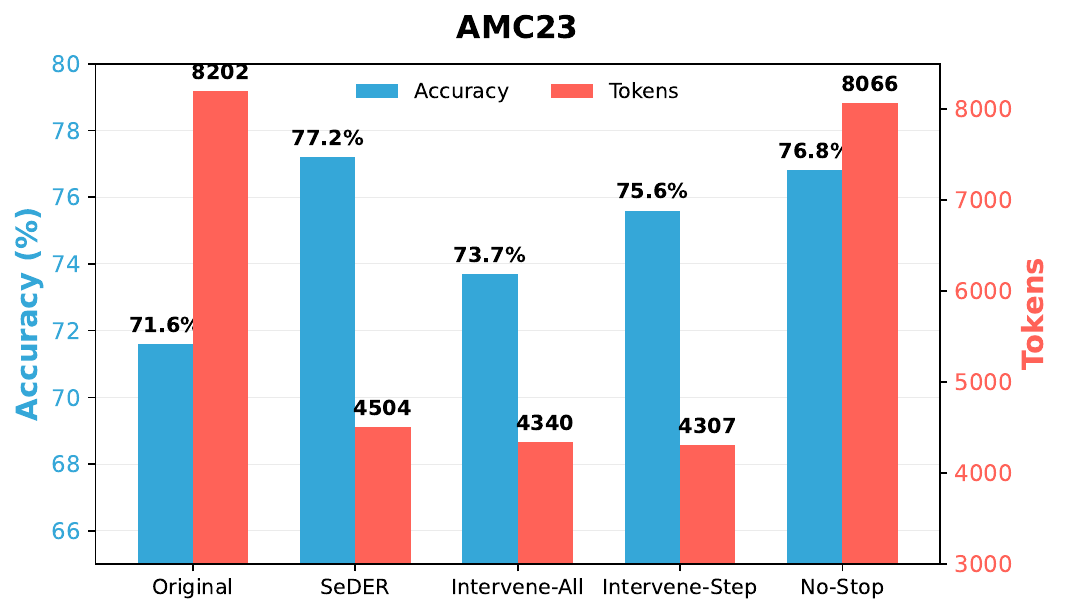}
        \caption{AMC23}
        \label{fig:inference_amc23}
    \end{subfigure}

    \caption{Ablation study of different inference strategies. Blue bars show accuracy, while red bars show the average reasoning-trace length.}
    \label{fig:inference_ablation}
\end{figure*}

Figure~\ref{fig:inference_ablation} compares these variants with our default method. Confidence- and uncertainty-based intervention achieves the highest accuracy. Intervene-Step performs slightly worse, whereas Intervene-All results in a larger accuracy drop. The first two strategies intervene at similar frequencies, approximately 2\% of generated tokens, while Intervene-All increases the intervention rate to approximately 7\%. This suggests that indiscriminate intervention at additional operator positions can be counterproductive. Disabling the stopping head has little effect on accuracy but substantially increases reasoning length, demonstrating its role in reducing redundant reasoning.

\subsection{Transferability}

We evaluate whether our method generalizes beyond the distribution of the training data. We apply the same trained decision-token and stopping heads, without additional training, to GPQA Diamond, an out-of-domain benchmark containing multiple-choice questions in physics, chemistry, and biology \citep{rein2024gpqa}. We use the same evaluation settings as above, with four rollouts per problem and a maximum generation length of 16,384 tokens. We compare against the original model, SFT, LASER, and NCoTS. Table~\ref{tab:transfer} reports accuracy and reasoning-trace length. For the 1.5B model, our method achieves slightly lower accuracy than LASER, whereas for the 7B model it achieves the highest accuracy. These results suggest that the learned reasoning control can transfer beyond the training domain, although the smaller model appears more sensitive to distribution shift.

\begin{table}[ht]
\caption{Transferability results on GPQA Diamond. 1.5B and 7B denote DeepSeek-R1-Distill-Qwen-1.5B and DeepSeek-R1-Distill-Qwen-7B, respectively.}
\label{tab:transfer}
\begin{center}
\small
\begin{tabular}{ll|ccccc}
\hline

Model & Metric
& Original
& SFT
& LASER
& NCoTS
& SeDER \\
\hline
\multirow{2}{*}{1.5B}

& Acc
& 33.8
& 31.9
& \textbf{35.0}
& 33.5
& 34.4 \\
& Length
& 7300
& 6953
& 6000
& 6017
& 6247 \\
\hline

\multirow{2}{*}{7B}
& Acc
& 44.4
& 42.7
& 46.3
& 42.5
& \textbf{46.8} \\
& Length
& 6600
& 6785
& 3789
& 3992
& 4808 \\
\hline

\end{tabular}
\end{center}
\end{table}

\subsection{Comparison with Operator-Level Imitation}
\label{sec:imitation}

To further evaluate the effectiveness of our counterfactual preference learning mechanism, we compare SeDER with a matched operator-level imitation baseline. This comparison examines whether the improvements arise from our proposed utility-based preference construction or can be achieved by simply imitating operators in successful reasoning trajectories.

The imitation baseline uses the same successful reference trajectories, uncertain decision-token positions, frozen backbone, and linear decision-token head architecture as SeDER. However, instead of constructing counterfactual utilities and weighted preference pairs, it directly learns to predict the reference operator using a standard cross-entropy loss:
\begin{equation}
\mathcal{L}_{\mathrm{imit}} = -\frac{1}{N} \sum_{i=1}^{N} \log \frac{\exp(s_\phi(o_i^+ \mid h_i))}{\sum_{o \in \mathcal{O}} \exp(s_\phi(o \mid h_i))}.
\label{eq:imit-loss}
\end{equation}
Here, $o_i^+$ denotes the reference operator at an uncertain decision position, and $h_i$ is the corresponding hidden representation from the frozen backbone. Unlike SeDER, this baseline does not use counterfactual utility evaluation, utility-based filtering, or preference weighting.

During inference, both methods use identical intervention criteria, top-$K$ candidate operators, reranking procedures, and stopping heads. Therefore, the main difference lies in the supervision used to train the decision-token head.

Table~\ref{tab:imitation} compares SeDER with the matched operator-level imitation baseline. SeDER achieves higher accuracy than operator imitation, indicating that the improvements cannot be attributed solely to imitating operators from successful reasoning trajectories. Instead, the counterfactual utility-based preference learning procedure provides additional benefits by evaluating alternative reasoning directions and constructing utility-weighted training pairs. Together with the ablation results in Section~\ref{sec:ablation}, these findings further support the effectiveness of our proposed preference-learning mechanism.

\begin{table}[t]
\caption{Comparison with the matched operator-level imitation baseline. Acc denotes accuracy (\%) and Length denotes average reasoning-trace length. 1.5B and 7B denote DeepSeek-R1-Distill-Qwen-1.5B and DeepSeek-R1-Distill-Qwen-7B, respectively.}
\label{tab:imitation}
\begin{center}
\small
\begin{tabular}{ll|cccc}
\hline
\multirow{2}{*}{Model} & \multirow{2}{*}{Method}
& \multicolumn{2}{c}{MATH-500}
& \multicolumn{2}{c}{AMC23} \\
& & Acc & Length & Acc & Length \\
\hline

\multirow{3}{*}{1.5B}
& Original & 83.9 & 5042 & 71.6 & 8202 \\
& Operator Imitation & 82.5 & 3141 & 73.8 & 3927 \\
& SeDER & \textbf{87.1} & 3166 & \textbf{77.2} & 4504 \\
\hline

\multirow{3}{*}{7B}
& Original & 92.6 & 4017 & 88.4 & 6433 \\
& Operator Imitation & 91.3 & 2987 & 90.0 & 4150 \\
& SeDER & \textbf{93.7} & 2617 & \textbf{92.2} & 4508 \\
\hline

\end{tabular}
\end{center}
\end{table}

\section{Conclusion}

We introduced SeDER, a lightweight self-teaching framework for controlling both the direction and length of reasoning. A decision-token head redirects uncertain reasoning transitions, while a stopping head detects when sufficient reasoning has been completed. Both are trained from the base model's own successful rollouts while keeping the underlying model frozen. Across multiple mathematical reasoning benchmarks, SeDER improves accuracy while reducing reasoning length.

Future work includes jointly modeling decision and stopping behavior within a unified reasoning-control mechanism, rather than using separate heads. Another promising direction is to move beyond discrete surface-form decision tokens and explore reasoning control directly in latent representations. Extending SeDER to broader reasoning domains and larger models is also of interest.

\bibliographystyle{plainnat}
\bibliography{iclr2027_conference}

\appendix
%\section{Appendix}
\section{Additional Method Details}

\subsection{Canonical Operator Mapping}
\label{app:operators}

Following \citet{ling2026neural}, the decision-token head operates over a predefined set of canonical reasoning operators. Our full operator set is
\[
\begin{aligned}
\calO = \{&
\texttt{Thus}, \texttt{Therefore}, \texttt{So}, \texttt{Then},
\texttt{Hence},\\
&
\texttt{But}, \texttt{However}, \texttt{Wait}, \texttt{Hmm},
\texttt{Option}, \texttt{Maybe},\\
&
\texttt{Alternatively}, \texttt{Alternative}, \texttt{Another},\\
&
\texttt{If}, \texttt{Since}, \texttt{Given}, \texttt{Because},
\texttt{Let}, \\
&
\texttt{Now}, \texttt{First}, \texttt{Alright},
\texttt{The}, \texttt{I}, \texttt{Simplify}, \texttt{Yes}
\}.
\end{aligned}
\]
Surface forms that differ only in leading whitespace or capitalization are
mapped to the same canonical operator, except for the explicitly
case-sensitive operators \texttt{I} and \texttt{First}. Each canonical
operator may therefore correspond to multiple token IDs in the base
vocabulary. During candidate construction and inference, their base-model
probabilities are summed to obtain the canonical-operator probability.
For initialization of the decision-token head, the output-head vectors of
all token IDs mapped to the same canonical operator are averaged to
initialize the corresponding row of $W$.

\subsection{Stopping-Head Details}
\label{app:stop-details}

\paragraph{Answer-arrival detection.}
To construct stopping labels, we retain successful rollouts and identify the
earliest token at which the generated reasoning prefix contains an answer
equivalent to the gold answer. We first scan likely answer boundaries,
including every 16 tokens and tokens containing common answer-boundary
characters or markers such as \texttt{boxed}, \texttt{answer}, and
\texttt{final}. At each candidate position, we extract and normalize the
answer from the prefix and compare it with the gold answer using exact,
multiple-choice, numeric, and symbolic matching. If no candidate boundary
matches, we fall back to scanning all tokens. Once a matching region is
found, we scan from the beginning of the reasoning span to locate the exact
earliest matching token $t^\star$. Tokens before $t^\star$ receive label
$0$ and tokens from $t^\star$ onward receive label $1$, with the loss
restricted to the reasoning span.

\paragraph{Windowed training.}
Long reasoning traces are partitioned into windows of at most 2,048 tokens
with a stride of 1,024 tokens. A window covering the transition around
$t^\star$ is additionally retained when necessary so that the
continue-to-stop transition is represented during training. Padding tokens
and tokens outside the reasoning span are excluded from the stopping loss.
The base model and decision-token head remain frozen while the copied
decoder block and binary stopping classifier are optimized.

\paragraph{Inference and temporal voting.}
At inference time, the stopping head is evaluated after each generated
token within the reasoning span using at most the most recent 2,048 tokens.
A token produces a positive stop vote when
$p_{\mathrm{stop},t}\ge\tau_s$. We use a voting window of five recent
predictions and trigger an early exit when at least three are positive.
In our experiments, we set $\tau_s=0.7$. Once triggered, SeDER appends the
tokenization of \texttt{</think>}, closes the reasoning span, and returns
generation to the frozen base model for final-answer generation.

\section{Additional Experimental Setup Details}
\label{app:experiment}

\subsection{Training}
\label{app:training}
We use the same training data construction procedure described in
Section~\ref{sec:method}. For each model, we sample 5,000 questions from
DeepScaleR-Preview and generate four rollouts per question, with a maximum generation length of 6,000 tokens per rollout. We use a local
branch length of $L=32$, set both the alignment and stability coefficients
to 1, and use confidence and margin thresholds of 0.2 and 0.3,
respectively. This produces 42,676 decision-token preference pairs for
DeepSeek-R1-Distill-Qwen-1.5B and 39,117 pairs for
DeepSeek-R1-Distill-Qwen-7B.

For decision-token-head training, we use a prefix window of $M=512$,
a pairwise margin of $m_{\mathrm{tr}}=0$, a learning rate of
$1\times10^{-4}$, weight decay of 0.01, and a per-GPU batch size of 8.
Training is performed on four GPUs, corresponding to an effective batch
size of 32, for 16 epochs. This gives approximately 21K and 20K
optimization steps for the 1.5B and 7B models, respectively. The resulting
pairwise preference accuracy is approximately 75\% for the 1.5B model and
81\% for the 7B model.

For stopping-head training, we use a maximum window length of 2,048 tokens with a stride of 1,024, yielding 29,164 and 27,716 training windows for the 1.5B and 7B models, respectively. We use a learning rate of $1\times10^{-4}$, weight decay of 0.01, and a per-GPU batch size of 2. Training is performed on four GPUs, corresponding to an effective batch size of 8, for 4 epochs. The resulting token-level classification accuracy is approximately 82\% for both models.

\subsection{Evaluation}
\label{app:evaluation}
We evaluate SeDER on four mathematical reasoning benchmarks: MATH-500
\citep{hendrycksmath2021}, GSM8K \citep{cobbe2021training}, AMC23, and
AIME24. We generate four rollouts per problem for MATH-500 and GSM8K and
eight rollouts for AMC23 and AIME24. We use a sampling temperature of 0.6
and top-$p$ of 0.95. The maximum generation length is 16,384 tokens for
MATH-500 and GSM8K and 32,768 tokens for AMC23 and AIME24.

For decision-token intervention, we use a prefix window of $M=512$, a
confidence threshold of 0.2, and an operator-margin threshold of 0.3.
Under these settings, uncertain decision tokens account for approximately
2\% of all generated tokens. We set the stopping threshold to 0.7 and use
a majority-vote criterion over recent stop-head predictions, as described
in Appendix~\ref{app:stop-details}.

%\paragraph{Repetition detection and fallback.}
We occasionally observe degenerate generations during
decision-token intervention, such as repetitive token
or phrase loops. To handle these cases, we monitor
each generated rollout for consecutive repetitions
of text segments of up to 32 characters, with a
repetition threshold of three occurrences.

When repetition is detected, we discard the affected
rollout and regenerate the response using the original
frozen model without SeDER intervention. If all four
initial SeDER rollouts for a problem encounter repetition,
we mark the problem as problematic for SeDER and stop
further SeDER generation for that problem. Instead,
we generate four responses using the original model.
We report Pass@1
accuracy and average reasoning-trace length over the
resulting valid outputs.

Such cases are rare. On MATH-500 with the 1.5B model,
31 out of 2,000 rollouts (1.55\%) trigger repetition
fallback. Including discarded generations adds 61,690
tokens to the 6,332,000 reasoning tokens reported for
SeDER, resulting in 6,393,690 attempted reasoning tokens.
Compared with 10,084,000 tokens for the original model,
SeDER therefore achieves a 36.59\% reduction in total
reasoning-token consumption, compared with the originally
reported 37.21\% reduction.

\subsection{SFT Baseline}
\label{app:sft}
For the SFT baseline, we select the shortest correct rollout for each training problem, resulting in 2,966 training trajectories for the 1.5B model and 3,437 for the 7B model. For both model sizes, we use a learning rate of $1\times10^{-5}$, weight decay of 0.1, and a per-GPU batch size of 1. Training is performed on four GPUs with 8 gradient-accumulation steps, corresponding to an effective batch size of 32, for 4 epochs.

\section{Ablation Study}
\label{app:ablation}

We conduct ablation studies covering both data construction and inference strategies. Since the decision-token head is the primary component of our method, we focus mainly on its design choices. We report results for the 7B model on MATH-500 and AMC23 in this section.

\paragraph{Utility score.}
As described in Section~\ref{sec:pot}, the utility score used to construct preference pairs consists of alignment and stability components. We evaluate the contribution of each component by setting its coefficient to zero in Eq.~\ref{eq:utility} while keeping all other training and inference settings unchanged. Table~\ref{tab:ablation-utility_7b} reports the resulting accuracy and reasoning length. The results for the 7B model show a similar overall pattern. Removing the alignment component leads to a modest decrease in accuracy, whereas removing the stability component has a smaller effect and can even slightly improve accuracy on AMC23. This suggests that alignment with the successful reference continuation provides the primary preference signal, while stability serves as a complementary measure of the reliability of alternative reasoning directions.

\begin{table}[t]
\caption{Ablation study of the utility score for the 7B model. Original denotes the base model, while Ours (SeDER) denotes the full setting used in the main results experiments.}
\label{tab:ablation-utility_7b}
\begin{center}
\small
\begin{tabular}{ll|cccc}
\hline
Dataset & Metric
& Original
& Ours (SeDER)
& No stability
& No alignment \\
\hline

\multirow{2}{*}{MATH-500}
& Acc
& 92.6
& \textbf{93.7}
& \textbf{93.7}
& 92.9 \\
& Length
& 4017
& 2617
& 2658
& 2563 \\
\hline

\multirow{2}{*}{AMC23}
& Acc
& 88.4
& 92.2
& \textbf{92.3}
& 91.5 \\
& Length
& 6433
& 4508
& 4529
& 4477 \\
\hline

\end{tabular}
\end{center}
\end{table}

\paragraph{Prefix window size.}
We use a 512-token look-back prefix window for the decision-token head during both training and inference, as defined in Eqs.~\ref{eq:dec_train_prefix} and \ref{eq:x_prefix_inference}. To examine the effect of this choice, we compare window sizes of 128, 512, and 1,024 tokens. As shown in Table~\ref{tab:window-ablation_7b}, a window size of 512 achieves the best overall performance. Both shorter and longer contexts lead to modest accuracy decreases.

\begin{table}[t]
\caption{Ablation study of the decision-token head prefix window size for the 7B model. Original denotes the base model, and SeDER-512 denotes SeDER with a 512-token prefix window.}
\label{tab:window-ablation_7b}
\begin{center}
\small
\begin{tabular}{ll|cccc}
\hline
Dataset & Metric
& Original
& SeDER-128
& SeDER-512
& SeDER-1024 \\
\hline

\multirow{2}{*}{MATH-500}
& Acc
& 92.6
& 93.6
& \textbf{93.7}
& 93.3 \\
& Length
& 4017
& 2634
& 2617
& 2615 \\
\hline

\multirow{2}{*}{AMC23}
& Acc
& 88.4
& 91.6
& \textbf{92.2}
& 91.4 \\
& Length
& 6433
& 4415
& 4508
& 4417 \\
\hline

\end{tabular}
\end{center}
\end{table}

\paragraph{Inference strategy.}
We further examine how the choice of intervention positions affects performance. In our default strategy, the decision-token head intervenes only at low-confidence, high-uncertainty operator positions, while the stopping head determines when to terminate reasoning. We compare against three variants. \emph{Intervene-All} applies the decision-token head to nearly all reasoning-operator positions by relaxing both the confidence and margin thresholds to 0.9.  \emph{Intervene-Step} instead applies the head at decision tokens following reasoning-step boundaries marked by the delimiter ``\texttt{\textbackslash n\textbackslash n}'', following prior work \citep{yang2025speculative, ling2026neural}. Finally, \emph{No-Stop} disables the stopping head while retaining our default decision-token intervention strategy.

\begin{figure*}[t]
    \centering

    \begin{subfigure}[t]{0.48\textwidth}
        \centering
        \includegraphics[width=\linewidth]{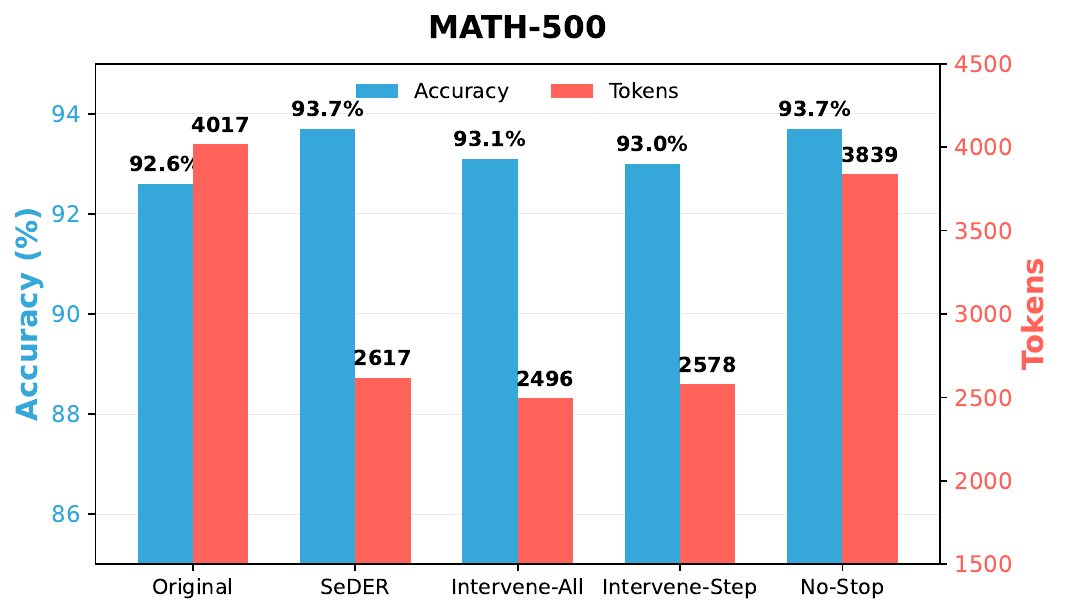}
        \caption{MATH-500}
        \label{fig:inference_math500_7b}
    \end{subfigure}
    \hfill
    \begin{subfigure}[t]{0.48\textwidth}
        \centering
        \includegraphics[width=\linewidth]{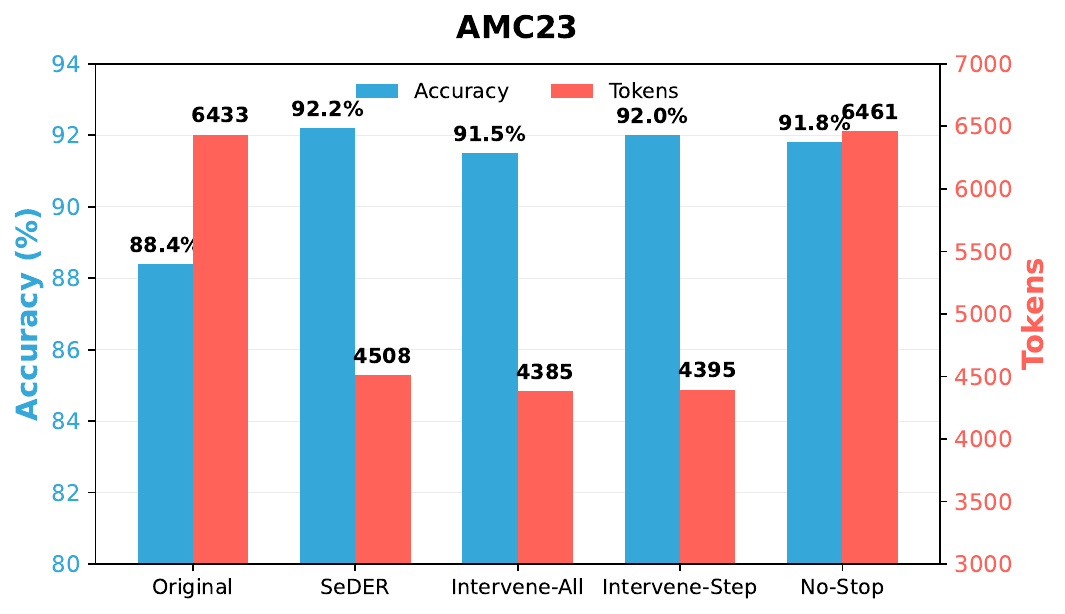}
        \caption{AMC23}
        \label{fig:inference_amc23_7b}
    \end{subfigure}

    \caption{Ablation study of different inference strategies for the 7B model. Blue bars show accuracy, while red bars show the average reasoning-trace length.}
    \label{fig:inference_ablation_7b}
\end{figure*}

Figure~\ref{fig:inference_ablation_7b} compares these variants with our default method. Confidence- and uncertainty-based intervention performs slightly better than the other intervention strategies, although the differences are small for the 7B model. Disabling the stopping head has little effect on accuracy but substantially increases reasoning length, demonstrating its role in reducing redundant reasoning.

\section{Qualitative Analysis}
\label{app:qualitative}

In this section, we present a qualitative comparison between SeDER and the original DeepSeek-R1-Distill-Qwen-1.5B model (Table~\ref{tab:qualitative}). SeDER identifies the first occurrence of a correct answer and injects \texttt{</think>} to terminate further reasoning, resulting in a reasoning length of only 545 tokens. In contrast, although the original model reaches the correct answer relatively early, it continues with multiple rounds of reflection and verification, leading to a substantially longer reasoning trace of 2602 tokens.

\begin{table}[t]
\centering
\small
\caption{Qualitative comparison of reasoning traces. SeDER reduces reasoning length by exiting immediately after the first correct answer is produced. The early-exit decision in SeDER and the subsequent reflection and verification process in the original model are highlighted in red.}
\label{tab:qualitative}

\begin{tabular}{@{}p{0.98\linewidth}@{}}
\hline

\textbf{Question:} 
Find the product of $6_8 \cdot 7_8$. Express your answer in base~$8$.
\\
\hline

\textbf{SeDER (545 tokens):} 
\texttt{<think>} Okay, so I need to multiply two octal numbers: 6 base 8 and 7 base 8, and then express the product in base 8. Hmm, octal means base 8, right? So each digit represents a power of 8. I remember that in base 10, whenI multiply numbers, I can do it the usual way, but here I need to be careful becausethe numbers are in base 8. Maybe I should convert them to base 10 first, multiply them, and then convertthe result back to base 8? That seems like a plan. Let me start by converting $6_8$ to base $10$. Since it's a single digit, 6 in base 8 is just 6 in base 10. Similarly, $7_8$ is $7_{10}$. So, 6 times 7 is 42 in base 10. Nowthe problem is, how do I convert 42 back to base 8? I think I need to divide 42 by 8 and find out how many times 8 goes into 42, and then take the remainder. So, 42 divided by 8 is 5 with a remainder of 2. So, 5 times 8 is 40, and adding the remainder gives me 42. So, $42$ in base $10$ is $52$ in base $8$ because $5\times 8 + 2 = 42$. \textcolor{red}{Therefore, $6_8$ times $7_8$ is $52_8$. Wait, let\texttt{</think>} To find} the product of $6_8 \cdot 7_8$ and express the answer in base $8$, follow these steps. Convert each octal number to base $10$: $6_8 = 6_{10}$ and $7_8 = 7_{10}$. Multiply the base-$10$ equivalents: $6_{10} \cdot 7_{10} = 42_{10}$. Convert the product back to base $8$: $42 \div 8 = 5$ with remainder $2$, so $42_{10} = 52_8$. Thus, the product of $6_8 \cdot 7_8$ in base $8$ is $\boxed{52_8}$.
\\
\hline

\textbf{Original (2602 tokens):} 
\texttt{\textless think\textgreater} Okay, so I need to multiply two numbers that are in base $8$, which is octal, right? The numbers are $6_8$ and $7_8$, and I need to find their product and express the answer also in base $8$. Hmm, I think I should start by converting them to base $10$ because I'm more familiar with multiplying in base $10$, and then I can convert the result back to base $8$. But wait, maybe I can do it directly in base $8$? I'm not sure if that's easier, but let me think. First, let me recall how multiplication works in different bases. In base $10$, we multiply each digit and carry over the numbers as needed. In base $8$, the same principles apply, but with digits from $0$ to $7$. So, perhaps I can perform the multiplication as if I'm in base $10$ and then convert the result to base $8$. That might be straightforward. Alright, let's write down the multiplication: $6_8 \times 7_8$. In base $10$, $6_8$ is equal to $6$ in base $10$, and $7_8$ is also $7$ in base $10$. So, $6$ multiplied by $7$ is $42$ in base $10$. Now, I need to convert $42$ back to base $8$. To convert $42$ to base $8$, I can divide $42$ by $8$ and find the quotient and remainder. $42$ divided by $8$ is $5$ with a remainder of $2$. So, that means $42_{10} = 52_8$ because $5 \times 8 + 2 = 42$. \textcolor{red}{Therefore, the product of $6_8$ and $7_8$ is $52_8$. Wait, let me verify this} because I want to make sure I didn't make a mistake. Maybe I should try ... \textcolor{red}{which is $52_8$. So, that's the same as before. Wait, but let me double-check}. Maybe I can ... \textcolor{red}{the product of $6_8$ and $7_8$ is $52_8$. Wait,} but let me double-check. Maybe I can think ... \textcolor{red}{So, the product is $52_8$. Alternatively, maybe} I can think of ... Thus, the product of $6_8 \cdot 7_8$ in base $8$ is $\boxed{52_8}$.
\\
\hline
\end{tabular}
\end{table}

\end{document}